\documentclass[letterpaper,journal]{IEEEtran}

\usepackage{amsmath,amssymb,amsfonts}
\usepackage{algorithmic}
\usepackage{algorithm}
\usepackage{array}
\usepackage{booktabs}
\usepackage{multirow}
\usepackage{textcomp}
\usepackage{url}
\usepackage{graphicx}
\usepackage{cite}
\usepackage{xcolor}
\usepackage[hidelinks]{hyperref}


\newtheorem{proposition}{Proposition}

\newcommand{\kAll}{five}
\newcommand{\seedRange}{$s_0$ to $s_{4}$}
\newcommand{\mMainSacFilFs}{29.6}
\newcommand{\mMainFilFs}{25.3}
\newcommand{\crowdLatencyMs}{64.4}
\newcommand{\aggrLatencyMs}{60.2}
\newcommand{\PoolSixN}{3{,}000}
\newcommand{\PoolSixFailTwelveFil}{2.07}
\newcommand{\propTwoActiveMean}{0.054}
\newcommand{\propTwoActiveMax}{0.19}
\newcommand{\tabMain}{%
\multicolumn{6}{@{}l}{\textit{Rule-based references}} \\
Rule-Reactive & 3.8/27.4 & 10.22 & 0.55 & $-$14.52$^{*}$ & -- \\
Rule-Cautious & 0.0/48.4 & 11.77 & 0.58 & $-$15.14$^{*}$ & -- \\
\midrule
\multicolumn{6}{@{}l}{\textit{Online planners (no training)}} \\
Planner (5-cmd) & 0.2/0.0 & \textbf{5.58} & 0.57 & $-$7.43 & -- \\
Planner (11-cmd) & 0.0/0.2 & 5.70 & \textbf{0.44} & \textbf{$-$7.03} & -- \\
\midrule
\multicolumn{6}{@{}l}{\textit{Learned controllers (with shared speed cap)}} \\
DAgger~\cite{ross2011reduction} & 0.0/1.4 & 5.76 & 0.62 & $-$7.95$^{*}$ & 13.9 \\
Discrete SAC~\cite{christodoulou2019soft} & 0.4/0.0 & 5.96 & 0.47 & $-$7.67 & 29.6 \\
SSAC~\cite{ma2025ssac} & 0.0/1.8 & 7.14 & 0.62 & $-$9.22$^{*}$ & 5.1 \\
CVaR-CPO~\cite{zhang2025cvar} & 0.0/9.0 & 8.93 & 0.69 & $-$11.16$^{*}$ & 3.9 \\
Lag-U~\cite{zhang2024lagu} & 0.0/5.2 & 8.35 & 0.71 & $-$10.62$^{*}$ & 6.6 \\
\textbf{PG-QRSAC (Ours)} & \textbf{0.0/0.0} & 5.71 & 0.51 & $-$7.25 & 25.3 \\}
\newcommand{\tabRobustness}{%
Planner (5-cmd) & 1.4/0.0 & $-$7.79 & \textbf{0.0/2.6} & \textbf{$-$8.19} & 0.2/0.2 & \textbf{$-$7.83} & \textbf{0.4/5.4} & $-$10.66 & 0.2/1.6 & $-$7.52 & \textbf{0.40/1.63} & $-$8.24 \\
Planner (11-cmd) & 1.4/0.0 & $-$7.64 & 0.2/6.8 & $-$8.76 & \textbf{0.2/0.0} & $-$8.00 & 0.6/8.4 & $-$10.82 & \textbf{0.0/0.2} & \textbf{$-$6.81}$^{*}$ & 0.40/2.60 & \textbf{$-$8.18} \\
Discrete SAC & 0.8/0.4 & $-$7.77$^{*}$ & 1.0/5.0 & $-$9.48 & 1.2/0.0 & $-$8.68$^{*}$ & 0.4/6.6 & $-$10.25 & \textbf{0.2/0.0} & $-$7.28 & 0.67/2.00 & $-$8.52$^{*}$ \\
SSAC & 0.0/1.2 & $-$8.49$^{*}$ & 0.0/4.0 & $-$10.10$^{*}$ & 0.0/2.2 & $-$9.56$^{*}$ & 0.0/10.6 & $-$11.05$^{*}$ & 0.2/0.8 & $-$8.64$^{*}$ & 0.03/3.43 & $-$9.51$^{*}$ \\
CVaR-CPO & 1.4/7.2 & $-$11.71$^{*}$ & 0.0/10.0 & $-$11.35$^{*}$ & 0.0/11.4 & $-$11.45$^{*}$ & 0.0/26.2 & $-$12.92$^{*}$ & 0.0/7.4 & $-$10.49$^{*}$ & 0.23/11.87 & $-$11.51$^{*}$ \\
Lag-U & 0.2/5.8 & $-$10.36$^{*}$ & 0.0/6.8 & $-$10.84$^{*}$ & 0.0/5.8 & $-$10.76$^{*}$ & 0.0/19.0 & $-$12.37$^{*}$ & 0.0/8.2 & $-$10.35$^{*}$ & 0.03/8.47 & $-$10.88$^{*}$ \\
\textbf{PG-QRSAC (Ours)} & \textbf{0.4/0.4} & \textbf{$-$7.36} & 0.4/3.8 & $-$8.86 & 0.6/0.0 & $-$8.14 & 0.4/5.6 & \textbf{$-$10.13} & 0.6/0.2 & $-$7.37 & 0.40/1.67 & $-$8.19 \\}
\newcommand{\tabAblations}{%
\textbf{Full PG-QRSAC} & \textbf{0.0/0.0} & $-$7.25 & \textbf{25.3} & 6.6 & 178 \\
Scalar critic & 0.2/0.0 & $-$7.34 & 30.0 & 7.6 & 204 \\
w/o Crash oversampling & 0.2/0.2 & $-$7.35 & \textbf{25.3} & \textbf{5.6} & 191 \\
w/o Uncapped KL prior & 0.0/0.2 & $-$7.26 & 27.2 & 10.8 & 225 \\
Permanently filtered (11-cmd) & 0.2/0.0 & \textbf{$-$7.10} & 30.2 & 30.2 & 5 \\
w/o Cap (rollout-free) & 6.8/0.0 & $-$10.99 & -- & 6.6 & 178 \\
\midrule
\multicolumn{6}{@{}l}{\textit{Fixed-actor deployment filter (1{,}000 ep., main + em.)}} \\
Filter & C/T (\%) & $U$ & Upward & \multicolumn{2}{c}{$\Delta U$ vs.\ cap} \\
\midrule
\textbf{5-cmd scalar cap (Ours)} & \textbf{0.1/0.1} & \textbf{$-$7.14} & 0 & \multicolumn{2}{c}{--} \\
11-cmd per-action mask & 0.0/1.4 & $-$7.22 & 78 & \multicolumn{2}{c}{$-$0.08} \\
w/o Cap (game belief) & 10.7/0.1 & $-$14.18 & 0 & \multicolumn{2}{c}{$-$7.04$^{*}$} \\}

\begin{document}
\bstctlcite{IEEEexample:BSTcontrol}

\title{Game-Guided Distributional Reinforcement Learning With Asymmetric Speed Capping for Vehicle--Pedestrian Interaction}

\author{Dongang~Liu, Zhidong~Wang, Dachuan~Li,~\IEEEmembership{Member,~IEEE}, Chen~Lv,~\IEEEmembership{Senior~Member,~IEEE}, Jing~Na,~\IEEEmembership{Member,~IEEE}, and Chuan~Hu%
\thanks{This work was supported in part by the Start-Up Fund of Shanghai Jiao Tong University, in part by the Outstanding Youth Science Foundation Project (Overseas) of the National Natural Science Foundation of China under Grant 24Z990200855, and in part by the Shenzhen Science and Technology Program under Grant KJZD20230923114220042. (\textit{Corresponding authors: Chen Lv; Chuan Hu.})}%
\thanks{Dongang Liu and Chuan Hu are with the School of Mechanical Engineering, Shanghai Jiao Tong University, Shanghai 200240, China (e-mail: dongangliu@sjtu.edu.cn; chuan.hu@sjtu.edu.cn).}%
\thanks{Zhidong Wang and Chen Lv are with the School of Mechanical and Aerospace Engineering, Nanyang Technological University, Singapore 639798 (e-mail: ZHIDONG001@e.ntu.edu.sg; lyuchen@ntu.edu.sg).}%
\thanks{Dachuan Li is with the Research Institute for Trustworthy Autonomous Systems, Southern University of Science and Technology, Shenzhen 518055, China (e-mail: lidc3@mail.sustech.edu.cn).}%
\thanks{Jing Na is with the Faculty of Mechanical and Electrical Engineering and the Yunnan Key Laboratory of Intelligent Control and Application, Kunming University of Science and Technology, Kunming 650500, China (e-mail: najing25@kust.edu.cn).}%
}

\markboth{PREPRINT}%
{LIU \MakeLowercase{\textit{et al.}}: GAME-GUIDED DISTRIBUTIONAL RL WITH ASYMMETRIC SPEED CAPPING FOR VEHICLE--PEDESTRIAN INTERACTION}

\AddToHookNext{shipout/foreground}{\put(0.5\paperwidth,-15pt){\makebox(0,0){\scriptsize
This work has been submitted to the IEEE for possible publication. Copyright may be transferred without notice, after which this version may no longer be accessible.}}}
\IEEEaftertitletext{\vspace{-1.3\baselineskip}}
\maketitle

\begin{abstract}
Autonomous vehicles at unsignalized pedestrian crossings must select a speed before pedestrian intent is clear. Passing first and yielding can both be safe, whereas intermediate speeds may cause conflict. In safe reinforcement learning, model-based action masking can prune feasible speeds under model mismatch, while persistent training filters censor blocked-proposal outcomes from replay and limit lower-tail critic learning. We propose a prior-guided quantile-regression soft actor-critic controller using asymmetric speed capping, lifting a downward-only scalar cap after capped exploration and restoring it at deployment. One belief-conditioned bounded-rationality game over decoupled rollouts jointly yields this interpolated cap and a fine-grid soft prior. Twin quantile critics learn exposed return distributions while stored priors anchor a categorical actor ranking speeds by conditional value-at-risk. Analysis proves fixed-policy contraction, bounds single-backup lower-tail optimism in quantile-averaged soft evaluation, and splits excess model risk into cap-interpolation and below-cap ranking terms. Across six CARLA suites, the controller clears all unobstructed crossings in the main evaluation and achieves the lowest pooled failure rate ($\PoolSixFailTwelveFil\%$) and highest utility among the compared learned controllers at about $24$~ms per decision on nominal scenes. Under one shared cap, it significantly outperforms discrete soft actor-critic and safe reinforcement learning baselines in utility and fails significantly less often than discrete soft actor-critic, while matching online game planners in collisions and utility with fewer timeouts than the fine planner.
\end{abstract}

\begin{IEEEkeywords}
Autonomous driving, conditional value-at-risk, distributional reinforcement learning, safe reinforcement learning, vehicle--pedestrian interaction.
\end{IEEEkeywords}

\section{Introduction}
\label{sec:intro}

\begin{figure*}[!t]
  \centering
  \includegraphics[width=0.87\textwidth]{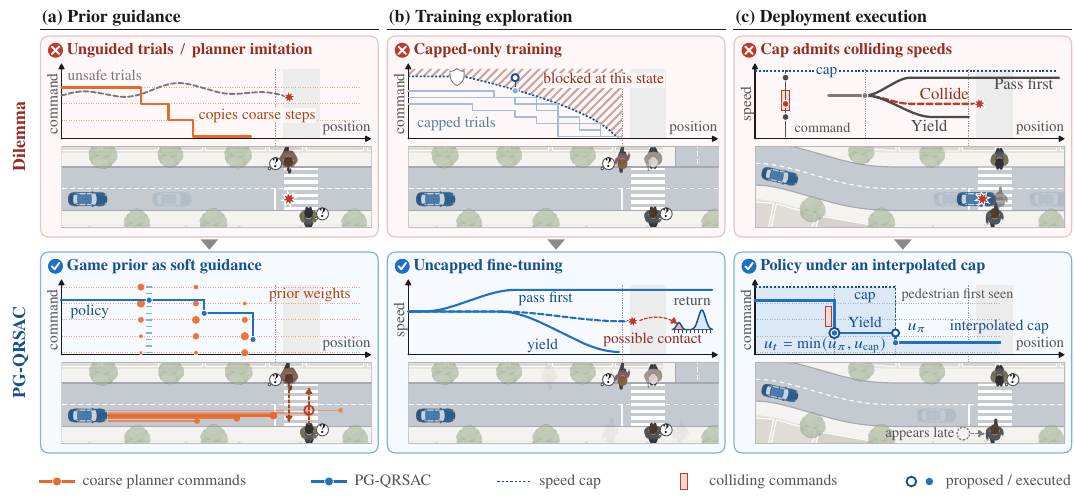}
  \caption{Schematic speed decisions at unsignalized crossings (road geometries illustrative), pairing each difficulty (top) with our design (bottom). (a) Unguided trials risk contact while direct imitation copies coarse braking steps. Marker size indicates coarse game-prior weights guiding a fine-grid actor. (b) An active training cap stores the clipped command rather than the blocked proposal, whereas uncapped fine-tuning exposes lower-tail returns for blocked speeds. (c) Passing first and yielding are both safe while an intermediate speed collides. A permissive scalar cap admits all three, allowing the actor to yield while clipping late hazards when another pedestrian appears.}
  \label{fig:teaser}
\end{figure*}

\IEEEPARstart{U}{rban} autonomous driving at unsignalized pedestrian crossings requires timely longitudinal speed decisions without explicit right-of-way coordination~\cite{najm2007precrash}. As the vehicle approaches, a pedestrian may slow down, hesitate at the curb, or step into the lane, and studies of human road users link these decisions to perceived arrival times and mutual response expectations~\cite{markkula2023explaining,kalantari2023nash}. Because the same approach speed may elicit different pedestrian responses, the vehicle must choose its speed before the crossing order becomes clear. Under this uncertainty, a slow approach lets the pedestrian cross first, while a steady approach lets the vehicle clear the crosswalk when the pedestrian yields at the curb. An intermediate speed, by contrast, can bring both into the conflict zone together~\cite{fiorini1998velocity} (Fig.~\ref{fig:teaser}). The feasible speed set can therefore comprise two separated regions divided by an interior hazard band, with their safety depending on hidden pedestrian intent. In addition, rare collisions can cause two speeds with similar expected outcomes to carry sharply different lower-tail risks~\cite{bellemare2017distributional,rockafellar2000optimization}.

Existing methods address separate parts of this challenge. Online game-theoretic planners model interactive responses~\cite{fisac2019hierarchical,schwarting2019social} and assess prospective collision risks of crossing maneuvers~\cite{dang2025dynamic}, yet multi-pedestrian branching raises planning cost and hidden intent leaves commands scored under an approximate response model. Reinforcement learning (RL) optimizes closed-loop returns directly, but unguided exploration risks collisions whereas imitating a coarse planner inherits abrupt braking steps (Fig.~\ref{fig:teaser}(a)). Shield-based safe RL uses model-based filters to restrict unsafe actions~\cite{alshiekh2018safe,carr2023partialshield}, which raises two structural difficulties in crossing control. At execution, masking individual speeds trusts the approximate model across the full action set and can discard options that remain feasible in closed loop. During off-policy training, keeping a shield active records the executed command rather than the blocked proposal~\cite{wang2025shielded,krasowski2023provably} (Fig.~\ref{fig:teaser}(b)). Replay then lacks realized returns for blocked proposals, forcing the critic to extrapolate lower-tail values where rare crashes separate commands with similar means~\cite{fujimoto2019off,zhang2025cvar}, yet an approximate-model filter can still admit hazardous speeds under interaction mismatch or occlusion. Shielded off-policy learning thus faces a fundamental tension between deployment action restriction and exposing blocked-proposal returns during training.

This paper builds on the observation that a downward-only scalar speed cap plays asymmetric roles across deployment and training. At deployment, it acts as a one-sided intervention that lowers only proposals exceeding the cap without pushing slower proposals upward, preserving both crossing orders whenever passing first is admissible while leaving interior below-cap hazards for the policy to rank (Fig.~\ref{fig:teaser}(c)). During training, lifting the cap after capped exploration allows the policy to explore previously clipped speeds and record their realized returns before the cap is restored at deployment. Based on this insight, we propose Prior-Guided Quantile-Regression Soft Actor-Critic (PG-QRSAC), pairing this cap with a fine-grid soft prior projected from a coarse game rather than imitating coarse commands. Our main contributions are as follows.
\begin{enumerate}
  \item \textit{Asymmetric training and deployment speed capping.} We formalize a training--deployment capping schedule that separates capped exploration and deployment clipping from uncapped fine-tuning, mitigating replay censorship. We also decompose expected excess model risk into bounded cap-interpolation and below-cap ranking terms.
  \item \textit{Dual-use belief-conditioned coarse game.} We develop a belief-conditioned level-$k$ game that jointly yields an interpolated sub-grid speed cap and a fine-grid soft prior from one evaluation, combining speed-based type updates, social preferences separated from survival risk, and reward-aligned costs. Decoupled single-agent rollouts keep trajectory counts linear in visible pedestrians for real-time closed-loop execution.
  \item \textit{Prior-anchored distributional learning after cap lifting.} We propose a three-stage actor-critic curriculum using twin quantile critics for return distributions, a categorical actor representing passing-first and yielding modes under conditional value-at-risk (CVaR), and a forward Kullback--Leibler (KL) anchor to game priors to curb drift. We prove fixed-policy Wasserstein contraction and bound single-backup lower-tail optimism for quantile-averaged soft evaluation.
\end{enumerate}

The remainder of this paper is organized as follows. Section~\ref{sec:related} reviews related work, Sections~\ref{sec:problem} and~\ref{sec:method} formulate the problem and controller, Section~\ref{sec:experiments} presents CARLA benchmarks, mechanism ablations, and stress tests, and Section~\ref{sec:conclusion} concludes the paper.

\section{Related Work}
\label{sec:related}

\subsection{Interaction Modeling and Behavioral Inference}
Interactive predictors and game-theoretic planners anticipate surrounding responses in driving~\cite{huang2023gameformer,lidard2024blending} and support risk shaping via game world models~\cite{hu2026gtr2l}, while scene-decomposition safe RL restricts unsafe actions~\cite{bouton2019scene}. Explicit interaction models pair online intent inference~\cite{bai2015intention,lin2026hierarchical} with cognitive-hierarchy quantal responses~\cite{camerer2004cognitive,mckelvey1995quantal} and social value orientation (SVO)~\cite{schwarting2019social,dang2025dynamic}, consistent with empirical yielding factors~\cite{tian2025interacting,lobjois2007age,faria2010collective}. However, standalone execution under approximate interaction models remains sensitive to model mismatch and coarse action sets, leading to abrupt braking or timeouts. Updating beliefs from walking speeds, we use one belief-conditioned game over decoupled rollouts to yield a projected prior and speed cap.

\subsection{Safety Shielding and Guided Exploration}
Logical shields~\cite{alshiekh2018safe,krasowski2023provably}, control-barrier or predictive safety filters~\cite{ames2019control,wabersich2023data}, and energy-index, uncertainty, or dual-constraint safe RL~\cite{ma2025ssac,zhang2024lagu,hu2026lstc} enforce safety during learning or execution. Shielded schedules keep filtering active throughout training~\cite{wang2025shielded}, deactivate an early shield after initial training~\cite{carr2023partialshield}, or train and deploy under one certified permissive filter~\cite{oh2026filter}. Guided RL shapes exploration via online imitation~\cite{ross2011reduction}, trajectory constraints~\cite{dai2026tchug}, or teacher roll-ins~\cite{uchendu2023jump}, while pessimistic regularization curbs fine-tuning drift~\cite{kumar2020conservative,nakamoto2023calql}. Physics-informed human guidance~\cite{zhang2026pihgrl} fades during training and deploys the learned policy without it, similarity-based rewards sustain human guidance after suspension~\cite{dai2025sustainable}, and online safety-value rescoring re-ranks candidate trajectories~\cite{gao2026soad}. Yet persistent filtering~\cite{wang2025shielded,oh2026filter} withholds blocked-proposal returns from replay and per-action masking can redirect slower proposals upward, whereas full intervention withdrawal~\cite{carr2023partialshield,zhang2026pihgrl} shifts runtime safety entirely to the learned policy. Our controller instead lifts a downward-only speed cap after capped exploration while keeping stored game priors to anchor the actor, then restores it at deployment.

\subsection{Distributional and Risk-Sensitive RL}
Soft actor-critic (SAC) methods rank actions by expected soft return~\cite{haarnoja2018soft,christodoulou2019soft}, using twin critics to curb overestimation~\cite{fujimoto2018addressing}. Distributional RL models return distributions via quantile regression~\cite{bellemare2017distributional,dabney2018distributional} and distributional SAC updates~\cite{kuznetsov2020tqc,duan2022distributional}, supporting CVaR~\cite{rockafellar2000optimization,lim2022distributional}, adaptive CVaR motion planning~\cite{zhao2026acdrl}, and distributional cost bounds~\cite{yang2021wcsac,zhang2025cvar}. These works shape risk within the learned policy, whereas we return censored outcomes to replay, place a categorical actor across both sides of the hazard band, and bound quantile-averaging bias~\cite{lichtendahl2013averaging}.

\section{Problem Formulation and Preliminaries}
\label{sec:problem}

\subsection{Chance-Constrained Crossing Formulation}
We consider an ego vehicle $E$ interacting with $N$ pedestrians ($j\in\{1,\dots,N\}$) at an unsignalized crossing, modeling longitudinal speed control as a partially observable Markov decision process with discount factor $\gamma\in(0,1)$ and decision interval $\Delta t$ until clearance, contact, or time limit $T_{\max}$. Each pedestrian has unobserved latent attributes (intent, social preferences, gap sensitivity, and desired speed) that induce heterogeneous inattentive, yielding, and probing behaviors possibly lying outside the surrogate model family~\cite{markkula2023explaining,tian2025interacting}. At each step, the vehicle receives observation $o_t$ containing ego kinematics, speed limit $v_{\lim}$, and visible pedestrian positions, headings, and velocities. Occluders can delay sighting~\cite{najm2007precrash} (Fig.~\ref{fig:framework}(a)) and gaze or intent labels are unavailable.

A low-level controller tracks a normalized speed command $u_t\in[-1,1]$ mapped linearly from a stop to $v_{\lim}$, with fine discrete actions $a_t\in\mathcal A$ mapped to $u_t=u(a_t)$. The policy input $\mathbf{s}_t\in\mathbb R^{d_s}$ stacks ego speed $v_{E,t}$, preceding acceleration and command, relative pedestrian kinematics, arrival-time gaps, occupancy flags, and intent estimates from Section~\ref{sec:belief}, zero-padding unused slots.

Let $h_t$ denote the observation and action history up to step $t$. The reference objective maximizes discounted return while limiting collision probability over the next $H$ steps,
\begin{equation}
  \max_{\pi}\; \mathbb{E}_{\pi}\!\left[\sum_{t \ge 0} \gamma^t r_t\right] \quad \text{s.t.} \quad \Pr_{\pi}\!\big(\mathcal{C}_{t,H} \mid h_t, u_t\big) \le \delta,\;\;\forall t,
  \label{eq:cc_pomdp}
\end{equation}
where $\delta\in(0,1)$ is the risk budget and $\mathcal C_{t,H}$ denotes at least one collision within the next $H$ steps under the environment dynamics, whereas Section~\ref{sec:method} constructs a tractable surrogate for planning and capping. Yielding and passing first can both satisfy Eq.~\eqref{eq:cc_pomdp} while an intermediate speed violates it (Fig.~\ref{fig:teaser}(c)), meaning that feasible speeds do not always form a single interval from a stop up to one maximum speed. The reward sums time, braking, and terminal costs,
\begin{align}
 r_t={}&-\Delta t-c_{\mathrm{hb}}\Delta t\,\mathbb I[\dot v_{E,t}<-a_{\mathrm{hb}}]
          -c_{\mathrm{sm}}(-\dot v_{E,t}-a_{\mathrm{sm}})_+\nonumber\\
 &-c_{\mathrm{coll}}\mathbb I_{\mathrm{coll}}
     +c_{\mathrm{succ}}\mathbb I_{\mathrm{succ}}-c_{\mathrm{to}}\mathbb I_{\mathrm{to}} ,
 \label{eq:reward}
\end{align}
where $\dot v_{E,t}$ is ego longitudinal acceleration, $(x)_+ = \max(0,x)$, $\mathbb I[\cdot]$ is the indicator function, $0<a_{\mathrm{sm}}<a_{\mathrm{hb}}$ are deceleration thresholds, $\mathbb I_{\mathrm{coll}}$, $\mathbb I_{\mathrm{succ}}$, and $\mathbb I_{\mathrm{to}}$ indicate terminal collision, clearance, and timeout, and $c_{\mathrm{hb}}, c_{\mathrm{sm}}, c_{\mathrm{coll}}, c_{\mathrm{succ}}, c_{\mathrm{to}} > 0$ are cost and reward weights. For episode-level comparison across planners and learned policies without shaping terms, we evaluate the undiscounted physical utility
\begin{equation}
  U = -T_{\mathrm{pass}} - c_{\mathrm{hb}}\,T_{\mathrm{hb}} - c_{\mathrm{coll}}\,\mathbb{I}_{\mathrm{coll}},
  \label{eq:utility}
\end{equation}
where $T_{\mathrm{pass}}$ is clearance time (capped at $T_{\max}$ on contact or non-clearance) and $T_{\mathrm{hb}}$ accumulates time with $\dot v_{E,t} < -a_{\mathrm{hb}}$.

\subsection{Distributional Soft Actor-Critic Preliminaries}
\label{sec:prelim}
Treating $\mathbf s_t$ as an approximate Markov state (dropping time subscripts below), maximum-entropy RL~\cite{haarnoja2018soft,christodoulou2019soft} for a stochastic policy $\pi$ over $\mathcal A$ and temperature $\alpha>0$ adds policy entropy to the return, with soft action value
\begin{multline}
 Q^\pi_{\mathrm{soft}}(\mathbf s,a)=\mathbb E\Big[r+\gamma\sum_{a'\in\mathcal A}\pi(a'\mid\mathbf s')\\
 \times\big(Q^\pi_{\mathrm{soft}}(\mathbf s',a')-\alpha\log\pi(a'\mid\mathbf s')\big)\Big],
 \label{eq:soft_bellman}
\end{multline}
where $r$ is the single-step reward and $\mathbf s'$ is the next state, with zero continuation at termination. Distributional RL~\cite{bellemare2017distributional} represents the random return $Z^\pi(\mathbf s,a)$ by its quantile function, approximated at $M$ fractions $\tau_m=(m-1/2)/M$~\cite{dabney2018distributional}, with $p$-Wasserstein distance $W_p$ given by the $L^p(0,1)$ distance between quantile functions ($1\le p\le\infty$). For an integrable return variable $X$ and tail level $\eta\in(0,1)$, the lower-tail CVaR~\cite{rockafellar2000optimization} is
\begin{equation}
 \mathrm{CVaR}_\eta(X)=\frac{1}{\eta}\!\int_0^\eta\! F_X^{-1}(\tau)d\tau=\max_{z}\{z-\eta^{-1}\mathbb E[(z-X)_+]\},
 \label{eq:cvar}
\end{equation}
where $F_X^{-1}$ is the quantile function of $X$. It averages the lowest fraction $\eta$ of returns and approaches $\mathbb E[X]$ as $\eta\to 1$.

\section{Prior-Guided Distributional Control}
\label{sec:method}

\begin{figure*}[!t]
  \centering
  \includegraphics[width=0.87\textwidth]{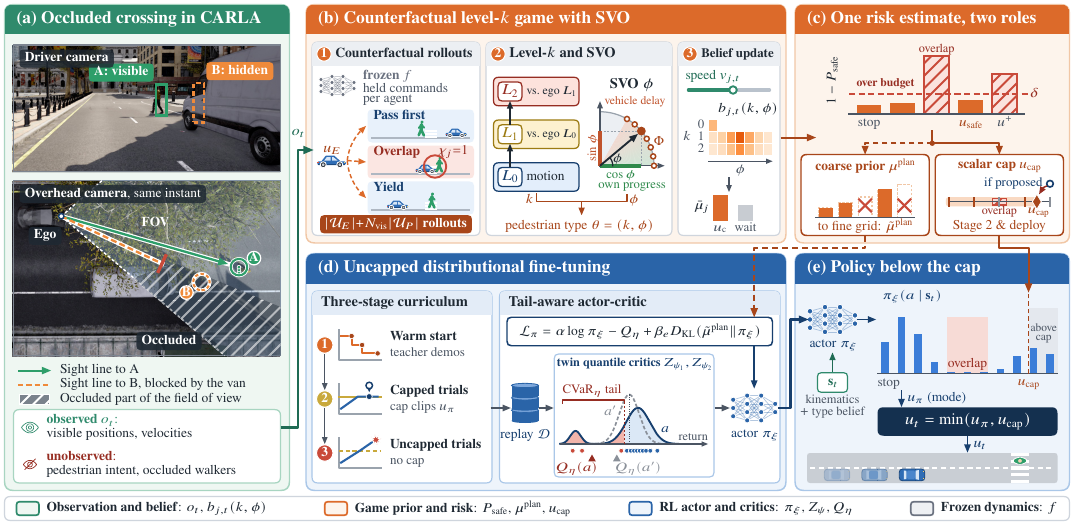}
  \caption{Overview of PG-QRSAC at an occluded crossing. (a) Synchronized CARLA views show visible pedestrian A and occluded pedestrian B. Panels (b) to (e) are schematic. (b) Frozen single-agent dynamics and pairwise contact checks feed a level-$k$ game with speed-updated beliefs. (c) For pedestrian A, the coarse prior excludes an over-budget speed while the scalar cap clips only above-cap proposals (open circle). Risk bars use a square-root scale. (d) Stored priors anchor the actor while uncapped fine-tuning supplies lower-tail crashes to twin quantile critics. (e) At deployment, the actor proposes its most probable speed, which executes unchanged below $u_{\mathrm{cap}}$.}
  \label{fig:framework}
\end{figure*}

PG-QRSAC is a closed-loop decision system that couples a belief-conditioned level-$k$ game with distributional RL and asymmetric speed capping (Fig.~\ref{fig:framework}). One coarse-grid evaluation jointly produces a projected fine-grid soft prior and a downward-only speed cap. After capped exploration, the cap is lifted to expose realized returns of previously clipped speeds while stored priors anchor a categorical CVaR actor, and is restored at deployment as a one-sided safeguard.

\subsection{Motion Prediction, Pedestrian Response, and Belief Update}
\label{sec:rollouts}\label{sec:planner}\label{sec:belief}
\subsubsection{Motion Prediction Under Held Commands}
The coarse vehicle commands form an ordered set $\mathcal U_E$, and the pedestrian maneuver set $\mathcal U_P$ includes crossing $u_{\mathrm c}$. Given public kinematics and a held command, a residual network $f$ corrects a rate-limited kinematic model to predict one trajectory per agent and command (Fig.~\ref{fig:framework}(b)). Fitted offline to active-crossing single-agent trajectories and frozen during RL, $f$ leaves curb-side hesitation to the online belief update. For $N_{\mathrm{vis}}$ visible pedestrians, decoupled single-agent rollouts predict $|\mathcal U_E|+N_{\mathrm{vis}}|\mathcal U_P|$ trajectories instead of $|\mathcal U_E||\mathcal U_P|^{N_{\mathrm{vis}}}$ joint branches and check each vehicle--pedestrian pair for swept-footprint overlap across $H$ steps, making both rollout and overlap costs scale linearly with $N_{\mathrm{vis}}$ for fixed grids and horizon. The contact indicator $\chi_j(u_E,u_j)$ marks any overlap under $(u_E,u_j)$, and the planner replans at each observation.

\subsubsection{Pedestrian Response With Survival-Separated SVO}
The planner considers a finite set $\Theta$ of surrogate pedestrian types. At level zero ($L_0$), pedestrians extrapolate current motion toward the lane. A strategic type $\theta=(k,\phi)$ combines reasoning depth $k\in\{1,\dots,k_{\max}\}$ with an SVO angle $\phi\in\Phi\subset[0,\pi/2]$~\cite{schwarting2019social} that weights personal progress against delay imposed on the vehicle. To prevent social preferences from discounting unavoidable-collision penalties as $\phi\to\pi/2$ under standard SVO, we separate unavoidable collision cost from negotiable progress and vehicle delay, defining utility $U_j$ and conflict risk $R_j$ for maneuver $u_j$ before lane entry as
\begin{align}
 U_j &= \cos\phi\big(G_j+\omega_p n_j\mathbb I[u_j=u_{\mathrm c}]-R_j\big)
          \nonumber\\
     &\quad-\sin\phi\, B_E(u_j)-c_{\mathrm{coll}}\chi_j^{\mathrm{un}}(u_j),\nonumber\\
 R_j &= \omega_1\bar\chi_j\big(1+\omega_2 B_E(u_j)\big)
        +\omega_3\mathbb I[v_{E,t}\ge v_{\mathrm{fast}}]B_E(u_j) ,
 \label{eq:ped_utility}
\end{align}
where, for maneuver $u_j$, $G_j$ is normalized walking distance, $n_j$ is the expected number of peers crossing under $L_0$ (capturing collective social information~\cite{faria2010collective}), $\bar\chi_j$ is the mean contact under the level-$(k-1)$ vehicle response, and $\chi_j^{\mathrm{un}}(u_j)$ marks contact under every vehicle command. Among contact-free commands, $B_E(u_j)$ is the minimum vehicle yielding cost (lost progress plus $c_{\mathrm{hb}}$-weighted hard braking from Eq.~\eqref{eq:reward}), capped at $B_{\max}$ and zero when contact is unavoidable. Positive weights $\omega_p$ and $\omega_{1:3}$ scale peer conformity, conflict aversion, and high-speed penalties above $v_{\mathrm{fast}}$, while rationality gain $\lambda_P>0$ maps $\lambda_P U_j$ to maneuver probabilities via softmax~\cite{mckelvey1995quantal,camerer2004cognitive}.

For level-zero vehicle responses, command weights decay around the current speed with Gaussian scale $\sigma_E$. At reasoning level $k$, pedestrians respond to the preceding vehicle level while evaluating peer conformity under $L_0$ motion, and the vehicle scores commands against level-$(k-1)$ pedestrian responses via Eqs.~\eqref{eq:psafe} and~\eqref{eq:planner_dist}. Once a pedestrian enters the lane, the surrogate assigns unit probability to crossing.

\subsubsection{Speed-Based Type Belief Update}
A pedestrian who slows near the curb may still resume crossing. Fixed-Share filtering~\cite{herbster1998tracking} accommodates such intent switches by mixing a fraction $\varepsilon$ of the nominal type prior $b_0$ into the preceding posterior before each approach-speed update. Let $b_{j,t}(\theta)$ be the updated type probability given observed speed $v_{j,t}$. For a strategic type, the likelihood of observed speed $v$ uses stored maneuver probabilities $p_\theta(u_j)$ from the previous step,
\begin{align}
 b_{j,t}(\theta)&\propto
 \big[(1-\varepsilon)b_{j,t-1}(\theta)+\varepsilon b_0(\theta)\big]\,
 \mathcal L(v_{j,t}\mid\theta),\nonumber\\
 \mathcal L(v\mid\theta)&=\sum_{u_j\in\mathcal U_P}p_\theta(u_j)
          \mathcal N\big(v;\bar v_k(u_j),\sigma^2\big),
 \label{eq:likelihood}
\end{align}
where $\bar v_k(u_j)$ is the approach-speed center (estimated free-walking speed for $L_0$) and $\sigma$ is the speed noise scale. The belief posterior supplies reasoning-level probabilities and conditional mean strategic angle to $\mathbf s_t$, and stores type-conditioned maneuver probabilities $p_\theta(u_j)$ for the next step.

\subsection{Dual-Use Game Prior and Speed Cap}
\label{sec:prior}
Averaging type responses $p_\theta(u_j)$ over $b_{j,t}(\theta)$ gives $\bar\mu_j(u_j)=\sum_{\theta\in\Theta} b_{j,t}(\theta)p_\theta(u_j)$. Under a conditional-independence approximation across visible pedestrians, the surrogate probability of no contact under a held vehicle command is
\begin{equation}
 P_{\mathrm{safe}}(u_E)=
 \prod_{j\,\text{visible}}\left[1-\sum_{u_j\in\mathcal U_P}
         \bar\mu_j(u_j)\chi_j(u_E,u_j)\right].
 \label{eq:psafe}
\end{equation}
Let $\mathcal S_t=\{u_E\in\mathcal U_E\mid P_{\mathrm{safe}}(u_E)\ge 1-\delta\}$ be the coarse admissible set approximating Eq.~\eqref{eq:cc_pomdp}. For each command, $G_E$ is the predicted vehicle travel distance divided by the speed limit and $T^{\mathrm{roll}}_{\mathrm{hb}}$ is its predicted hard-braking duration. On $\mathcal S_t$ the prior uses a mild residual risk weight $c_{\mathrm{in}}$ to trade small probability differences against progress. Sharing $c_{\mathrm{hb}}$ and $c_{\mathrm{coll}}$ with Eq.~\eqref{eq:reward} partially aligns planner and RL costs. For command $u$, the score $J_E$ and prior are
\begin{align}
 J_E(u)&=G_E(u)-c_{\mathrm{hb}}T^{\mathrm{roll}}_{\mathrm{hb}}(u)
              -c_{\mathrm{in}}[1-P_{\mathrm{safe}}(u)],\nonumber\\
 \mu^{\mathrm{plan}}(u)&\propto
        \mathbb I[u\in\mathcal S_t]\exp\big(\lambda_E J_E(u)\big),
 \label{eq:planner_dist}
\end{align}
where $\lambda_E$ controls how strongly the prior favors higher scores, and the teacher executes $u^{\mathrm{teach}}_t = \arg\max_{u\in\mathcal S_t} J_E(u)$. When $\mathcal S_t=\emptyset$, the training prior and teacher restrict $\mathcal S_t$ in Eq.~\eqref{eq:planner_dist} to $\arg\max_{u\in\mathcal U_E} P_{\mathrm{safe}}(u)$ (breaking ties by progress and hard-braking costs) to retain informative soft targets during training, while evaluated online planners fall back to a full stop ($u=-1$) matching Eq.~\eqref{eq:cap}.

The same safety estimates set the speed cap for guided exploration and deployment. Let $u_{\mathrm{safe}}$ be the fastest admissible coarse command when $\mathcal S_t$ is nonempty, and if it has a higher neighbor $u^+$, let $q=P_{\mathrm{safe}}(u^+)$. Hard clamping at $u_{\mathrm{safe}}$ can induce abrupt slowdowns when $u^+$ barely violates $\delta$, whereas scaling an increment by $\zeta q$ ($\zeta>0$) smoothly unlocks sub-grid speeds while reverting to $u_{\mathrm{safe}}$ as $q\to 0$,
\begin{equation}
 u_{\mathrm{cap}}=
 \begin{cases}
 -1,&\mathcal S_t=\emptyset,\\
 1,&u_{\mathrm{safe}}=1,\\
 \min(1,u_{\mathrm{safe}}+\zeta q),&\text{otherwise}.
 \end{cases}
 \label{eq:cap}
\end{equation}
Unlike per-action masking, which trusts the approximate model at every speed and can redirect yielding proposals upward on misclassified slow speeds, the scalar cap clips only above $u_{\mathrm{cap}}$ and leaves below-cap ranking, including speeds outside the coarse prior, to the policy (Fig.~\ref{fig:framework}(c)).

\subsection{Prior-Anchored Distributional Policy Optimization}
\label{sec:rl}\label{sec:training}

\subsubsection{Quantile-Averaged Soft Critic}
For a categorical actor $\pi_\xi$ with parameters $\xi$ over fine actions $a\in\mathcal A$, each critic $Z_{\psi_i}$ predicts $M$ return quantiles per action at $\tau_m$ (Section~\ref{sec:prelim}). To construct a target, we sort the atoms within each of the two Polyak target networks and take their minimum at each rank~\cite{dabney2018distributional,fujimoto2018addressing}. At a given next state $\mathbf{s}'$, write $\pi_a=\pi_\xi(a\mid\mathbf{s}')$ and let $\bar z_{a,m}$ denote this minimum. With entropy temperature $\alpha$, the soft atoms $x_{a,m}$ and their averages $\hat v_m$ are
\begin{equation}
 x_{a,m}=\bar z_{a,m}-\alpha\log\pi_a,\qquad
 \hat v_m=\sum_{a\in\mathcal A}\pi_a x_{a,m}.
 \label{eq:target}
\end{equation}
Each target $y_m$ equals the observed reward $r$ plus $\gamma\hat v_m$ for a continuing transition, and equals $r$ at termination. To counter collision sparsity in off-policy replay, each training batch reserves a fixed share for stored terminal-crash transitions when available and draws the remaining transitions uniformly from $\mathcal D$, deliberately emphasizing rare contacts without importance correction while leaving continuing-step backups in Eq.~\eqref{eq:target} unchanged. Critic $i$ minimizes the pairwise quantile Huber loss~\cite{dabney2018distributional} (averaged over targets, summed over predictions),
\begin{equation}
 \mathcal L_Z(\psi_i)=\mathbb E_{\mathcal D}\!
 \left[\frac1M\sum_{m=1}^M\sum_{n=1}^M
 \rho^\kappa_{\tau_m}\!\left(y_n-Z_{\psi_i}^{(m)}(\mathbf s,a)\right)\right],
 \label{eq:qr_loss}
\end{equation}
where $\rho^\kappa_\tau(w)$ weights the Huber loss with threshold $\kappa$ by $|\tau-\mathbb I[w<0]|$. Averaging corresponding ranks keeps $M$ fixed atoms without sorting $|\mathcal A|M$ mixture atoms, weighting each lower tail by $\pi_a$ while crash oversampling increases the regression weight of rare crash transitions. Because averaging quantiles across actions can sit above the lower tail of the next-action mixture when only some actions carry crash risk, Proposition~\ref{prop:cvar_bias} establishes fixed-policy contraction and bounds this single-backup gap.

\begin{proposition}[Value and lower-tail bias of quantile averaging]
\label{prop:cvar_bias}
Fix a policy $\pi$ on finite $\mathcal A$, temperature $\alpha>0$, and bounded rewards under a Markov transition kernel. At each next state, let $X_a$ be the return for action $a$ shifted by $-\alpha\log\pi_a$, considering only actions of positive probability. Let $\hat V$ have the policy-weighted average of the quantile functions of $X_a$. Define $\mathcal T^\pi$ by the law of $r+\gamma\hat V$ after sampling the reward and next state, with zero continuation at termination.

(i) In the supremum over state--action pairs of $W_p$ (Section~\ref{sec:prelim}), $\mathcal T^\pi$ is a $\gamma$-contraction for $1\le p\le\infty$. Its unique fixed point has mean $Q^\pi_{\mathrm{soft}}$ satisfying Eq.~\eqref{eq:soft_bellman}, on distributions with uniformly bounded $p$th moments (or support for $p=\infty$).

(ii) At a fixed next state choose $A'\sim\pi$ and draw $Z_{\mathrm{mix}}$ from $X_{A'}$. For $0<\eta<1$, let $\nu_a$ be the lower $\eta$-quantile of $X_a$ with $\mathrm{CVaR}_\eta$ from Eq.~\eqref{eq:cvar} ($\eta=M_\eta/M$ in Eq.~\eqref{eq:q_eta}). Then
\begin{multline}
 0\le\mathrm{CVaR}_\eta(\hat V)-\mathrm{CVaR}_\eta(Z_{\mathrm{mix}})\\
 \le \mathbb E[\nu_{A'}]-\mathrm{CVaR}_\eta(\nu_{A'}).
 \label{eq:cvar_bias}
\end{multline}
\end{proposition}
\begin{IEEEproof}
(i) A weighted average of nondecreasing quantile functions is itself a quantile function, and the $L^p$ triangle inequality bounds the distance between two such averages by the policy-weighted average of the actionwise $W_p$ distances. Because the entropy shift cancels within each action, coupling two backups with the same reward and next state and scaling continuations by $\gamma$ yields the contraction. Completeness of the supremum metric with bounded policy entropy $\alpha\mathcal H(\pi)\le\alpha\ln|\mathcal A|$ yields a unique fixed point whose integrated quantile satisfies Eq.~\eqref{eq:soft_bellman}.

(ii) By Eq.~\eqref{eq:cvar}, define $g_a(z)=z-\eta^{-1}\mathbb E[(z-X_a)_+]$, which is maximized at $\nu_a$. Averaging the lowest quantiles gives $\mathrm{CVaR}_\eta(\hat V)=\mathbb E[g_{A'}(\nu_{A'})]$. In contrast, the mixture uses one common cutoff, yielding $\mathrm{CVaR}_\eta(Z_{\mathrm{mix}})=\max_z\mathbb E[g_{A'}(z)]$ and establishing the lower bound. Because the slopes of $g_a$ lie in $[1-1/\eta, 1]$, any cutoff $z$ satisfies
\begin{equation}
 g_a(\nu_a)-g_a(z)\le \nu_a-z+\eta^{-1}(z-\nu_a)_+ .
 \label{eq:tail_slope}
\end{equation}
Taking expectations over $A'$, minimizing over $z$, and applying Eq.~\eqref{eq:cvar} to $\nu_{A'}$ gives the upper bound.
\end{IEEEproof}

At $\eta=1$ both constructions share the same mean, and for $\eta<1$ the bound vanishes when supported actions share $\nu_a$, whereas equally likely deterministic soft returns $-L$ and $0$ for $L>0$ at $\eta=1/2$ attain $L/2$. Proposition~\ref{prop:cvar_bias} analyzes the fixed-policy evaluation operator, while training combines finite quantiles, twin-critic minimization, and crash oversampling.

\subsubsection{Prior-Anchored CVaR Actor and Three-Stage Curriculum}
With the $M$ atoms of each online critic ordered as $Z_{\psi_i,(1)}(\mathbf s,a)\le\dots\le Z_{\psi_i,(M)}(\mathbf s,a)$, each action is scored by the mean of the lowest $M_\eta=\eta M$ rank-wise minima,
\begin{equation}
 Q_\eta(\mathbf s,a)=\frac{1}{M_\eta}\sum_{m=1}^{M_\eta}\min_{i\in\{1,2\}} Z_{\psi_i,(m)}(\mathbf s,a),
 \label{eq:q_eta}
\end{equation}
which evaluates candidate speeds by the lower tail of their return distribution as a one-step surrogate without state augmentation~\cite{lim2022distributional,zhang2025cvar}. We project the coarse prior onto the fine action grid through a Gaussian kernel $K(a\mid u_E)$ of bandwidth $\sigma_{\mathrm{proj}}$, centered at $u_E$ in command space and normalized over fine actions separately for each coarse command. The projected prior is
\begin{equation}
 \tilde\mu^{\mathrm{plan}}(a)
 =\sum_{u_E\in\mathcal U_E}\mu^{\mathrm{plan}}(u_E)\, K(a\mid u_E).
 \label{eq:proj}
\end{equation}
Normalizing each kernel $K(\cdot\mid u_E)$ over $\mathcal A$ preserves the total probability mass contributed by every coarse command.

Let $D_{\mathrm{KL}}$ denote forward KL divergence and $\mathcal D^{\mathrm{plan}}$ the prior-labeled replay transitions. At episode $e$, $\beta_e$ weights prior guidance on labeled states while the critic term averages over sampled states, yielding
\begin{align}
 \mathcal L_\pi(\xi)={}&\mathbb E_{\mathcal D,\pi_\xi}
       [\alpha\log\pi_\xi(a\mid\mathbf s)-Q_\eta(\mathbf s,a)]\nonumber\\
 &+\beta_e\,\mathbb E_{\mathcal D^{\mathrm{plan}}}
       [D_{\mathrm{KL}}(\tilde\mu^{\mathrm{plan}}\|\pi_\xi)] .
 \label{eq:actor_loss}
\end{align}
Taking only $\mathbf s$ as input, the categorical actor uses this mode-covering forward KL rather than mode-seeking reverse KL to resist uncapped drift and retain probability mass on both crossing orders when the prior supports both, whereas a unimodal Gaussian actor cannot represent both separated modes without placing mass across the hazardous interior band. Temperature $\alpha$ is tuned automatically toward target entropy $\bar{\mathcal H}$~\cite{christodoulou2019soft}.

Algorithm~\ref{alg:train} structures training into three stages ending at $E_1, E_2, E_3$, with KL weights fixed at $\beta_1$ and $\beta_2$ in Stages~1 and~2 and decayed linearly from $\beta_3$ to $\beta_{\min}>0$ in Stage~3. Stage~1 initializes replay and priors from the teacher, and Stage~2 explores under a soft cap that projects proposals exceeding $u_{\mathrm{cap}}+u_{\mathrm{tol}}$ onto the fine action nearest $u_{\mathrm{cap}}$ to populate $\mathcal D^{\mathrm{plan}}$. Projecting to the nearest fine action keeps training transitions on the discrete replay grid (exceeding the cap by at most half a grid step), whereas deployment clips directly via Eq.~\eqref{eq:conjunctive}. Stage~3 lifts the cap to expose critics over $\mathcal D$ to realized returns of previously clipped speeds while retained forward-KL anchoring on $\mathcal D^{\mathrm{plan}}$ limits actor drift (Fig.~\ref{fig:framework}(d)).

To avoid per-step game rollouts while preserving the posterior feature layout, next-state beliefs in all stages and current-state beliefs in Stage~3 replace $p_\theta(u_j)$ in Eq.~\eqref{eq:likelihood} with a rollout-free linear schedule decreasing in $\phi$ for $u_{\mathrm c}$. Because the deployed cap bounds speed only from above and relies on a surrogate model that can admit over-budget speeds under mismatch or occlusion, it leaves below-cap ranking to the learned policy. Uncapped simulation fine-tuning returns blocked outcomes to replay without physical risk.

\begin{algorithm}[!t]
\caption{Three-Stage Training of PG-QRSAC}
\label{alg:train}
\footnotesize
\begin{algorithmic}[1]
\REQUIRE Frozen $f$, planner, $\pi_\xi$, critics $\{Z_{\psi_i}\}_{i=1}^2$, $\mathcal D, \mathcal D^{\mathrm{plan}} \leftarrow \emptyset$
\FOR{Stage~1 ($e = 1, \dots, E_1$, step $t$)}
 \STATE Update $b_{j,t}$ (Eq.~\eqref{eq:likelihood}), form $\tilde\mu^{\mathrm{plan}}_t$ (Eqs.~\eqref{eq:planner_dist}, \eqref{eq:proj}), execute $a_t = \arg\min_{a\in\mathcal A}|u(a)-u^{\mathrm{teach}}_t|$.
 \STATE Append $(\mathbf s_t, a_t, r_t, \mathbf s_{t+1}, \tilde\mu^{\mathrm{plan}}_t)$ to $\mathcal D, \mathcal D^{\mathrm{plan}}$.
\ENDFOR
\STATE Fit $\pi_\xi$ via $\min_\xi \mathbb E_{\mathcal D^{\mathrm{plan}}}[D_{\mathrm{KL}}(\tilde\mu^{\mathrm{plan}}\|\pi_\xi)]$, update $(\psi_{1,2}, \xi, \alpha)$ via Eqs.~\eqref{eq:qr_loss}, \eqref{eq:actor_loss} at $\beta_e = \beta_1$.
\FOR{Stage~2 ($e = E_1+1, \dots, E_2$, step $t$)}
 \STATE Update $b_{j,t}$, compute $\tilde\mu^{\mathrm{plan}}_t, u_{\mathrm{cap}}$ (Eq.~\eqref{eq:cap}), sample $a_t \sim \pi_\xi(\cdot\mid\mathbf s_t)$.
 \STATE If $u(a_t) > u_{\mathrm{cap}} + u_{\mathrm{tol}}$, set $a_t \leftarrow \arg\min_{a\in\mathcal A}|u(a) - u_{\mathrm{cap}}|$.
 \STATE Execute $u(a_t)$, store in $\mathcal D, \mathcal D^{\mathrm{plan}}$, update $(\psi_{1,2}, \xi, \alpha)$ at $\beta_e = \beta_2$.
\ENDFOR
\FOR{Stage~3 ($e = E_2+1, \dots, E_3$, step $t$)}
 \STATE Update rollout-free $b_{j,t}$, execute $a_t \sim \pi_\xi(\cdot\mid\mathbf s_t)$, store in $\mathcal D$, update $(\psi_{1,2}, \xi, \alpha)$ via Eqs.~\eqref{eq:qr_loss}, \eqref{eq:actor_loss} with $\beta_e \to \beta_{\min}$.
\ENDFOR
\ENSURE Best saved checkpoint maximizing $\bar U - c_{\mathrm{val}}\hat p_{\mathrm{coll}}$ (validation mean utility $\bar U$, collision rate $\hat p_{\mathrm{coll}}$) on uncapped scenes (deploy via Eq.~\eqref{eq:conjunctive}).
\end{algorithmic}
\end{algorithm}
\subsection{Deployment Capping and Model-Risk Analysis}
\label{sec:filter}
\begin{figure}[!t]
  \centering
  \includegraphics[width=0.43\textwidth]{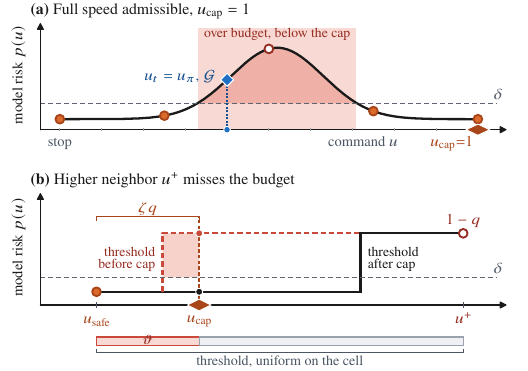}
  \caption{Schematic model contact risk under a scalar speed cap. Filled circles mark admissible coarse commands within the risk budget and open circles mark over-budget commands. (a) A fine-grid proposal below a permissive cap executes unchanged inside an interior hazard band, realizing the below-cap risk event. (b) Two risk profiles matching both coarse endpoints yield distinct risks depending on whether the within-cell jump occurs before or after the interpolated cap (Proposition~\ref{prop:envelope}(i)).}
  \label{fig:cap_risk}
\end{figure}

Although uncapped fine-tuning sharpens critic estimates on visited conflicts, unseen sudden-emergence geometries can leave residual critic optimism, motivating a restored one-sided cap at deployment. At each step, the game recomputes $u_{\mathrm{cap}}$ (corresponding to physical speed cap $v_{\mathrm{cap}}$) while the actor proposes its most probable command $u_\pi = u(\arg\max_{a\in\mathcal A}\pi_\xi(a\mid\mathbf s_t))$, executing (Fig.~\ref{fig:framework}(e))
\begin{equation}
 u_t=\min(u_\pi,u_{\mathrm{cap}}).
 \label{eq:conjunctive}
\end{equation}
Proposals below $u_{\mathrm{cap}}$ execute unchanged, including over-budget interior speeds (Fig.~\ref{fig:cap_risk}(a)), while higher proposals clip to $u_{\mathrm{cap}}$, whose risk depends on the unobserved within-cell threshold (Fig.~\ref{fig:cap_risk}(b)). Whenever $\mathcal S_t$ is nonempty, Eq.~\eqref{eq:cap} guarantees $u_{\mathrm{cap}} \ge u_{\mathrm{safe}}$, keeping clipped commands at or above the fastest admissible coarse speed rather than inside an interior hazard band below $u_{\mathrm{safe}}$, with any residual cap risk captured by Proposition~\ref{prop:envelope}(i).

\begin{proposition}[Risk at the cap and below it]
\label{prop:envelope}
Consider a decision step with $\mathcal S_t\neq\emptyset$, and let $p(u)$ denote the model contact risk at command $u$, matching $1-P_{\mathrm{safe}}(u)$ on $\mathcal U_E$.

(i) Suppose the fastest admissible command has a higher neighbor $u^+$. On the intervening cell, assume the risk stays at its left endpoint value until a uniformly distributed threshold and then jumps to $1-q$. Let $\Delta u_{\mathrm{grid}}$ be the cell width. If $0<\zeta\le\Delta u_{\mathrm{grid}}$, the cap stays in this cell and its expected risk over the threshold satisfies
\begin{align}
 \mathbb E[p(u_{\mathrm{cap}})]
 &\le\delta+\frac{\zeta}{\Delta u_{\mathrm{grid}}}\,q(1-\delta-q)\nonumber\\
 &\le\delta+\frac{\zeta}{4\Delta u_{\mathrm{grid}}}(1-\delta)^2.
 \label{eq:parabolic_bound}
\end{align}

(ii) Let $\Delta_p(u)=[p(u)-\delta]_+$ be the excess model risk of command $u$. Denote by $\mathcal G$ the event that the policy proposes a speed strictly below $u_{\mathrm{cap}}$ whose model risk exceeds $\delta$. Under (i), or with zero first term when $u_{\mathrm{safe}}=1$, for any policy, including a deterministic one,
\begin{equation}
 \mathbb E[\Delta_p(u_t)]\le
 \frac{\zeta}{\Delta u_{\mathrm{grid}}}\,q(1-\delta-q)
       +(1-\delta)\Pr(\mathcal G).
 \label{eq:executed_excess}
\end{equation}
\end{proposition}
\begin{IEEEproof}
(i) The cap advances by the fraction $\vartheta=\zeta q/\Delta u_{\mathrm{grid}}$ of the cell. Because the higher neighbor fails the budget, $q<1-\delta$ and $\vartheta<1$. A uniform threshold lies below the cap with probability $\vartheta$. With only the upper risk level exceeding the budget, the expected positive excess at the cap is $\vartheta(1-q-\delta)$. Adding $\delta$ gives the first line of Eq.~\eqref{eq:parabolic_bound}. The quadratic peaks at $q=(1-\delta)/2$, giving the second line. If $\zeta q>\Delta u_{\mathrm{grid}}$, the cap passes an interior $u^+$ or saturates at $u^+=1$, and the single-cell bound no longer applies.

(ii) When $u_\pi\ge u_{\mathrm{cap}}$, the executed excess equals $\Delta_p(u_{\mathrm{cap}})$. Its contribution to the expectation is at most $\mathbb E[\Delta_p(u_{\mathrm{cap}})]$ because $\Delta_p$ is nonnegative. Below the cap, the excess is zero outside $\mathcal G$ and at most $1-\delta$ on $\mathcal G$ because $p(u_\pi)\le1$. Taking expectations and applying (i) gives Eq.~\eqref{eq:executed_excess}.
\end{IEEEproof}

The decomposition in Eq.~\eqref{eq:executed_excess} separates single-step excess model risk across the two controller modules. Under the uniform within-cell threshold assumption, the cap-interpolation term is bounded explicitly by $\zeta$ and vanishes as $q\to 0$ or $q\to 1-\delta$ (or adds at most $L_c\zeta q$ when cell risk has Lipschitz constant $L_c$). The policy-dependent term $(1-\delta)\Pr(\mathcal G)$ is addressed by uncapped CVaR learning on realized returns. Whenever $p(u_{\mathrm{cap}})\le\delta$, including $u_{\mathrm{cap}}=1$ where the cap leaves every proposal unchanged (Fig.~\ref{fig:cap_risk}(a)), model risk exceeds $\delta$ on $\mathcal G$ alone and is governed by below-cap ranking.

\section{Experiments}
\label{sec:experiments}

\subsection{Experimental Setup and Baselines}
\label{sec:exp-setup}

\begin{figure*}[!t]
  \centering
  \includegraphics[width=0.87\textwidth]{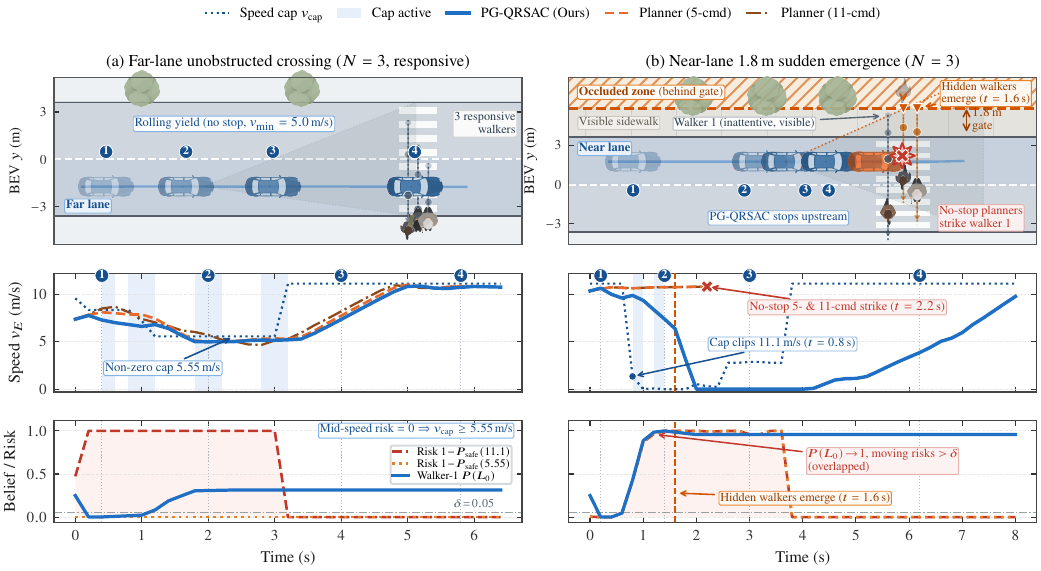}
  \caption{Three-pedestrian case studies (seed $s_0$, traced rerun) aligning top-down views with speed, cap, walker-1 belief, and risk traces at keyframes 1 to 4. (a) Unobstructed crossing. (b) Near-lane $1.8$~m emergence (planners without stop fallback).}
  \label{fig:traces}
\end{figure*}

\textit{Scenarios and evaluation suites.} All closed-loop experiments run in synchronous CARLA~0.9.15~\cite{dosovitskiy2017carla} on an unsignalized two-lane Town10HD boulevard with a $0.1$~s physics step, decision interval $\Delta t = 0.2$~s, speed limit $v_{\lim} = 11.1$~m/s, rollout horizon $T_{\max} = 30$~s, and a $12$~s clearance timeout (episodes exceeding $12$~s count as timeouts T in C/T across all tables and figures, while $U$ retains actual clearance time capped at $T_{\max}$). In each episode, $N \in \{1, 2, 3\}$ child, adult, and older pedestrians spawn across balanced arrival bands with age-dependent speeds, gap margins~\cite{lobjois2007age}, and continuously varying social preferences~\cite{schwarting2019social}, whereas the game uses a finite surrogate type set $\Theta$. All planners and learned controllers share one nominal prior $b_0$ whose level shares and coarse SVO distribution align with the simulated population. Learned controllers train solely on unobstructed crossings across \kAll{} seeds (\seedRange{}) and are evaluated on $100$ fixed held-out scenes per suite ($500$ episodes per suite, \PoolSixN{} total across six suites). Beyond unobstructed crossings, five zero-shot stress suites test parked-vehicle 3-D occlusion, out-of-family walkers with non-slowing approaches, mid-lane pauses, or dashes, zero-mean Gaussian observation noise ($0.2$~m position, $0.2$~m/s speed), dense four-to-five-pedestrian crowd waves (exceeding the training count of $1$ to $3$ walkers), and aggressive-population shift with heightened $L_0$ and $L_2$ shares. Sudden emergence~\cite{najm2007precrash} at $1.8$~m is retained as a mechanism probe for ablations and case studies (Table~\ref{tab:ablations}, Figs.~\ref{fig:traces}(b) and~\ref{fig:state_action}(b)).

\textit{Implementation and statistical protocol.} Each seed uses an independently pretrained frozen dynamics model $f$ from single-agent trajectories collected on a separate CARLA map, shared by all planners and learned controllers on that seed. Every learned controller trains for $2{,}000$ episodes per seed, with PG-QRSAC settings in Table~\ref{tab:hyper} and checkpoints selected on uncapped validation scenes via the score in Algorithm~\ref{alg:train}. In PG-QRSAC warm start, $20\%$ of teacher rollouts use a conservative fixed-$L_0$ belief to broaden early yielding coverage. On an NVIDIA RTX 4070 Ti SUPER GPU, batched rollouts run deployed PG-QRSAC in $22$ to $24$~ms per step (and the 11-command planner in about $26$~ms) within the $200$~ms interval, including under $1$~ms for the actor network. Tables report pooled collision/timeout (C/T) rates over $500$ episodes and across-seed means, with failure rate, utility, and override significance assessed by paired 95\% $t$-intervals over \kAll{} seeds.

\begin{table}[!t]
\centering
\caption{Core Hyperparameter Settings of PG-QRSAC}
\label{tab:hyper}
\footnotesize
\renewcommand{\arraystretch}{0.92}
\setlength{\tabcolsep}{2.5pt}
\begin{tabular}{@{}p{0.25\columnwidth}>{\raggedright\arraybackslash}p{0.72\columnwidth}@{}}
\toprule
Group & Settings \\
\midrule
Action grids & $d_s = 50$, $|\mathcal{U}_E| = 5$ ($\{1, 0.5, 0, -0.5, -1\}$), $|\mathcal{U}_P| = 2$, $|\mathcal{A}| = 11$ \\
Game \& belief & $k_{\max} = 2$, $|\Theta| = 15$ ($L_0$ plus $(k,\phi)\!\in\!\{1,2\}\!\times\!\Phi$, $\Phi=\{0^\circ,10^\circ,\dots,60^\circ\}$), $H = 20$ ($4.0$~s), $\lambda_P = 2.5$, $\lambda_E = 3.0$, $\varepsilon = 0.02$, $\sigma = 0.25$~m/s, $\sigma_E = 0.20\,v_{\lim}$, $\omega_p = 0.4$, $\omega_{1:3} = 0.6/0.4/0.25$, $B_{\max} = 8$, $v_{\mathrm{fast}} = 0.45\,v_{\lim}$ \\
Reward \& cap & $c_{\mathrm{coll}} = 50$, $c_{\mathrm{in}} = 5$, $c_{\mathrm{hb}} = 3$ ($a_{\mathrm{hb}} = 3$~m/s$^2$), $c_{\mathrm{sm}} = 0.05$ ($a_{\mathrm{sm}} = 2.4$~m/s$^2$), $c_{\mathrm{succ}} = 1$, $c_{\mathrm{to}} = 15$, $\delta = 0.05$, $\zeta = 0.42$, $u_{\mathrm{tol}} = 0.05$ \\
Quantile RL & $M = 32$, $\eta = 5/32$, $\kappa = 5$, $\gamma = 0.985$, $\bar{\mathcal H} = 0.22\ln|\mathcal A|$, replay $120{,}000$, Polyak $0.008$, batch $256$ ($4\%$ crash), $c_{\mathrm{val}} = 45$ \\
Curriculum & Cumulative $E_1/E_2/E_3 = 180/400/2{,}000$ ep., $\sigma_{\mathrm{proj}} = 0.16$, $\beta_1/\beta_2 = 0.45/0.40$, $\beta_3 = 0.25 \to \beta_{\min} = 0.01$ \\
Networks & Actor 256-256-128, twin critics 256-256 (AdamW, actor/critic lr $4\!\times\!10^{-4}$/$1.2\!\times\!10^{-3}$) \\
\bottomrule
\end{tabular}
\end{table}

\begin{table}[!t]
\centering
\caption{Closed-Loop Performance on Unobstructed Crossings}
\label{tab:main_results}
\footnotesize
\renewcommand{\arraystretch}{0.92}
\setlength{\tabcolsep}{0pt}
\begin{tabular*}{\columnwidth}{@{\extracolsep{\fill}}lccccc@{}}
\toprule
Controller & C/T (\%) & $T_{\mathrm{pass}}$ (s) & $T_{\mathrm{hb}}$ (s) & $U$ & Cap (\%) \\
\midrule
\tabMain
\bottomrule
\end{tabular*}
\\[2pt]
\parbox{\columnwidth}{\scriptsize $T_{\mathrm{pass}}$ averages episodes clearing within $T_{\max}$, and Cap is step-level override share. Bold marks best (lowest C+T). $^{*}$Significant paired $\Delta U$ vs.\ PG-QRSAC.}
\end{table}

\textit{Baselines.} We compare PG-QRSAC against nine baselines spanning rule-based control, online planning, imitation learning, standard RL, and constrained safe RL. Reading exact simulator states, Rule-Reactive brakes only for moving pedestrians within $0.5$~m of or beyond the crossing line, whereas Rule-Cautious stops for any pedestrian who has not cleared the lane. Planner (5-cmd) and Planner (11-cmd) execute Section~\ref{sec:prior} directly on coarse and fine grids with the same full-stop fallback on $\mathcal S_t = \emptyset$. Dataset Aggregation (DAgger)~\cite{ross2011reduction} starts from the same teacher warm start and then updates the actor solely by imitating the projected prior on learner-visited states. Discrete SAC~\cite{christodoulou2019soft} trains a categorical speed policy from scratch via maximum-entropy RL. Three adapted constrained safe RL baselines represent distinct safety designs. Safe Set Actor-Critic (SSAC)~\cite{ma2025ssac} enforces a proximity and time-to-collision energy safe set with its continuous tanh-Gaussian actor, CVaR-Constrained Policy Optimization (CVaR-CPO)~\cite{zhang2025cvar} bounds upper-tail cumulative safety costs via a quantile cost critic, and Lagrangian uncertainty-constrained safe RL (Lag-U)~\cite{zhang2024lagu} adds ensemble cost uncertainty to Lagrangian updates. Aside from continuous-action SSAC, all learned controllers act on the 11-command grid and share $\mathbf{s}_t$, Eq.~\eqref{eq:reward}, comparable backbones, and Eq.~\eqref{eq:conjunctive} (standalone rollouts in Section~\ref{sec:exp-robustness}).

\subsection{Main Closed-Loop Performance}
\label{sec:exp-main}

On unobstructed crossings, PG-QRSAC is the only controller in Table~\ref{tab:main_results} that avoids both collisions and timeouts, leading all learned baselines in mean utility. Without intent inference, rule-based heuristics face a sharp safety--liveness trade-off between collisions and frequent timeouts under Rule-Reactive and Rule-Cautious. Under the same full-stop fallback on $\mathcal S_t = \emptyset$, Planner (5-cmd) incurs a collision and coarse hard braking, whereas Planner (11-cmd) incurs one timeout with statistically indistinguishable paired utility. Using the coarse game as soft guidance for closed-loop learning, PG-QRSAC clears every unobstructed crossing with slightly less hard braking than Planner (5-cmd) at comparable utility. Whereas the fine-grid planner approaches the ceiling when the scene matches its surrogate model, Section~\ref{sec:exp-robustness} shows that PG-QRSAC achieves higher mean utility and strong safety under occlusion and dense four-to-five-pedestrian crowding.

A far-lane three-pedestrian crossing wave in Fig.~\ref{fig:traces}(a) illustrates how belief-conditioned capping and fine-grid learning cooperate in real time. Because all three walkers are responsive, the posterior $L_0$ belief stays below one-third and the coarse game keeps a moderate nonzero speed admissible even while flagging full speed as risky. While both planners first accelerate, PG-QRSAC moderates its approach with below-cap proposals and brief cap interventions, holds about $5$~m/s upstream without stopping, and accelerates once full-speed risk clears. Together, Figs.~\ref{fig:traces} and~\ref{fig:state_action}(c) show the learned policy executing both yielding and passing-first maneuvers rather than defaulting to uniform braking.

Evaluating all learned controllers under the shared deployment cap compares learned speed selection under identical runtime filtering. Under pure imitation of the training projected prior without stop fallback, DAgger inherits coarse braking and freezing timeouts, trailing PG-QRSAC significantly in utility. Relative to Discrete SAC, PG-QRSAC eliminates collisions and significantly lowers cap overrides from $\mMainSacFilFs\%$ to $\mMainFilFs\%$. Constrained safe RL baselines (SSAC, CVaR-CPO, and Lag-U) avoid collisions by slowing throughout the approach, trading away clearance speed and incurring timeouts with significantly lower utility.

\subsection{Ablation Study, Pre-Contact Critic Behavior, and Speed-Cap Analysis}
\label{sec:exp-ablation}
\label{sec:exp-filter}

\begin{figure}[!t]
  \centering
  \includegraphics[width=0.43\textwidth]{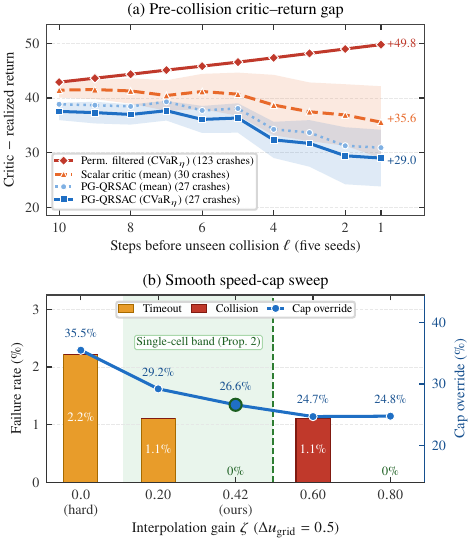}
  \caption{Pre-collision critic--return gaps and deployment cap sensitivity. (a) Critic mean or $\mathrm{CVaR}_\eta$ score minus realized return before observed collisions in $450$ uncapped unobstructed episodes ($95\%$ confidence bands). (b) Failure and override rates across interpolation gain $\zeta$ (seed $s_0$, $90$ scenes).}
  \label{fig:mechanism}
\end{figure}

\begin{table}[!t]
\centering
\caption{Ablation Study and Fixed-Actor Filter Comparison}
\label{tab:ablations}
\footnotesize
\renewcommand{\arraystretch}{0.92}
\setlength{\tabcolsep}{0.9pt}
\begin{tabular}{@{}lccccc@{}}
\toprule
Variant & Main C/T & Main $U$ & Cap (\%) & Raw Em. & Replay \\
\midrule
\tabAblations
\bottomrule
\end{tabular}
\\[2pt]
\parbox{\columnwidth}{\scriptsize Raw Em.\ (\%) is uncapped emergence collision rate and Replay is mean stored crashes per seed. Bottom compares filters in an independent paired rerun on the fixed actor ($1{,}000$ unobstructed and emergence episodes, Upward counts redirects). Bold marks best ($^{*}$significant $\Delta U$ vs.\ cap).}
\end{table}

Training ablations across all \kAll{} seeds in Table~\ref{tab:ablations} show why a competitive capped policy can still conceal uncapped-risk blindness. Because the deployment cap bounds speed only from above and relies on a surrogate model that can admit over-budget speeds under mismatch or occlusion, learning from exposed crashes enables proactive below-cap yielding rather than relying solely on runtime overrides. Keeping an 11-command planner active as teacher, prior, and cap throughout training (simultaneously varying grid resolution and cap persistence) achieves high capped utility yet leaves almost no crash transitions in replay. Because the learner rarely experiences contact, it collides in $27\%$ to $34\%$ of uncapped emergence episodes in every seed, compared with $2\%$ to $11\%$ for PG-QRSAC, and also collides in $123$ of $450$ uncapped unobstructed episodes versus $27$ for PG-QRSAC (Fig.~\ref{fig:mechanism}(a)), showing that its safety rests on the filter rather than on the learned policy. The remaining components play distinct roles. The forward-KL anchor guards against seed-dependent drift, as average capped utility barely changes without it yet one of five seeds reaches $30\%$ uncapped emergence collisions. The distributional critic reduces how often the policy requests more speed than the cap allows, with overrides rising significantly under a scalar critic alongside a main-suite collision. Removing crash oversampling reintroduces rare main-suite failures with no clear benefit on uncapped emergence.

Pre-contact critic audits directly reveal why uncapped fine-tuning matters and why deployment capping remains necessary (Fig.~\ref{fig:mechanism}(a)). One step before an unseen uncapped collision ($\ell = 1$), the permanently filtered critic still scores the state near zero as if the crossing were safe, whereas PG-QRSAC scores decline steadily over the preceding steps because blocked-proposal crashes returned to replay expose approaching conflict. A scalar critic trained without the cap already accounts for about two-thirds of the last-step gap reduction, consistent with cap lifting driving most of the drop, and the quantile critic lowers it further. Across seeds, PG-QRSAC predictions on stored replay crashes stay close to terminal reward, and on seed $s_0$ quantile-averaged and exact mixture lower-tail targets differ by median below $0.01$ ($95$th percentile $0.26$, Proposition~\ref{prop:cvar_bias}(ii)). Across all steps of all $450$ uncapped episodes without conditioning on collisions, mean critic predictions exceed realized returns by only $0.4$ for PG-QRSAC versus $9.7$ for the permanently filtered critic. Conditional on observed collisions, last-step $\mathrm{CVaR}_\eta$ scores still exceed return by about $+29$, motivating cap restoration.

Beyond restoring the cap, interpolating the coarse cap onto the fine grid governs override frequency (Fig.~\ref{fig:mechanism}(b)). On a $90$-scene seed-$s_0$ subset, hard clamping at $\zeta = 0$ raises overrides and times out twice, whereas $\zeta = 0.42$ clears every scene with substantially fewer overrides. Over a separate five-seed rerun on unobstructed and emergence crossings, $\zeta = 0$ and $\zeta = 0.42$ remain within $0.16$ in mean utility. Beyond the grid-width threshold, overrides flatten while a collision appears at $\zeta = 0.60$, offering no further gain.

\begin{table*}[!t]
\centering
\caption{Zero-Shot Generalization Across Five Stress Suites and Six-Suite Pooled Performance}
\label{tab:robustness}
\scriptsize
\renewcommand{\arraystretch}{0.92}
\setlength{\tabcolsep}{2.2pt}
\begin{tabular}{@{}lcccccccccccc@{}}
\toprule
\multirow{2}{*}{Controller} & \multicolumn{2}{c}{3-D Occlusion} & \multicolumn{2}{c}{Out-of-Family} & \multicolumn{2}{c}{Noise} & \multicolumn{2}{c}{Crowd (4 to 5)} & \multicolumn{2}{c}{Aggr. Shift} & \multicolumn{2}{c}{All 6 Pooled} \\
\cmidrule(lr){2-3} \cmidrule(lr){4-5} \cmidrule(lr){6-7} \cmidrule(lr){8-9} \cmidrule(lr){10-11} \cmidrule(lr){12-13}
 & C/T (\%) & $U$ & C/T (\%) & $U$ & C/T (\%) & $U$ & C/T (\%) & $U$ & C/T (\%) & $U$ & C/T (\%) & $U$ \\
\midrule
\tabRobustness
\bottomrule
\end{tabular}
\\[2pt]
\parbox{0.98\textwidth}{\scriptsize All 6 Pooled aggregates unobstructed crossings and the five stress suites (\PoolSixN{} episodes per controller). Rule-based controllers and DAgger appear in Table~\ref{tab:main_results} only. Bold marks lowest C+T and highest $U$. $^{*}$Significant paired $\Delta U$ vs.\ PG-QRSAC.}
\end{table*}

\begin{figure*}[!t]
  \centering
  \includegraphics[width=0.87\textwidth]{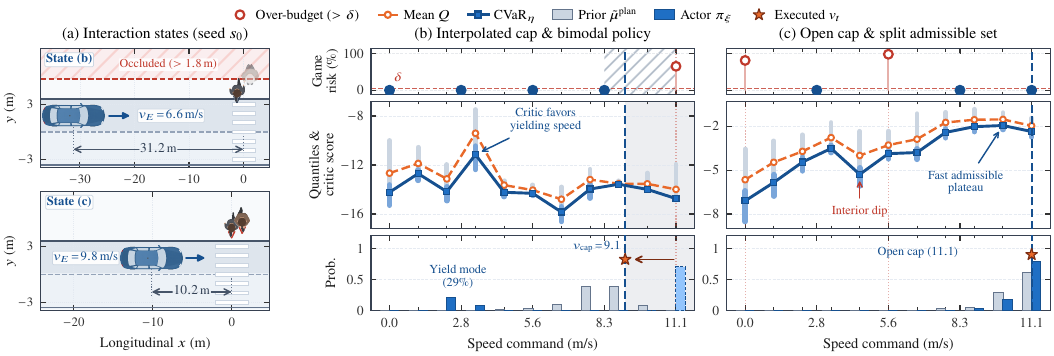}
  \caption{State-level decision audit on two held-out seed-$s_0$ states. (a) Top-down snapshots. (b, c) Coarse contact risk (filled admissible and open over-budget circles), quantile bars with mean and $\mathrm{CVaR}_\eta$ scores, prior versus actor probabilities, dashed speed cap, and executed-speed star.}
  \label{fig:state_action}
\end{figure*}

Two held-out seed-$s_0$ states in Fig.~\ref{fig:state_action} separate model-based capping from learned below-cap ranking, whose single-step excess risk is bounded by $(1-\delta)\Pr(\mathcal G)$ in Proposition~\ref{prop:envelope}(ii). Approaching the emergence crosswalk in Fig.~\ref{fig:state_action}(b), both the projected coarse prior and the interpolated cap still admit fast speeds. On this step the actor jumps from previous-step yielding to a fast proposal that $v_{\mathrm{cap}}$ clips, while the quantile critic already scores a yielding speed highest and the actor returns to yielding on the next step, illustrating the complementarity of capping and learned below-cap ranking. Conversely, in Fig.~\ref{fig:state_action}(c), mid-range speeds conflict with approaching walkers while stopping before the crosswalk is no longer feasible, splitting $\mathcal S_t$ into slow and fast admissible bands under an open cap. Both critic scores carve an interior dip and keep the actor on the fast admissible plateau in this state.

Across full-episode seed-$s_0$ steps, $4.0\%$ ($25$ open-cap steps) contain over-budget speeds below a feasible fast speed, and in the $21$ steps where a fine-grid command lies in an over-budget band, the executed command avoids it in $18$. Across steps with an unsafe upper neighbor, the Proposition~\ref{prop:envelope} cap-interpolation term averages $\propTwoActiveMean$ and peaks at $\propTwoActiveMax$, reflecting the bounded smoothing trade-off that reduces overrides at low failure rates.

Holding the trained PG-QRSAC actor fixed compares deployment filters under the same full-stop fallback on $\mathcal S_t = \emptyset$ (Table~\ref{tab:ablations}). The per-action mask executes the most probable admissible action, which can be faster than a blocked proposal. Even with the stop fallback, the finer 11-command mask (using 11-command game beliefs) still issues $78$ upward redirects on nonempty safe sets. The coarser scalar cap achieves lower total failures ($0.2\%$ versus $1.4\%$) and comparable utility with zero upward redirects. Removing the cap raises failures to about one episode in ten under game-rollout beliefs, a larger increase than under the rollout-free beliefs used in fine-tuning. Uncapped fine-tuning therefore does not replace the cap.

Deployment performance is also robust to belief and prior variations. Under the deployed cap, rollout-free and game-rollout beliefs achieve comparable utility (within $0.20$) and failure rates. Refitting the nominal prior $b_0$ from public trajectories or perturbing speed ratios by up to $25\%$ under a uniform prior likewise keeps seed $s_0$ failure-free with utility within $0.27$ of nominal.

\subsection{Zero-Shot Generalization Under Hazards and Noise}
\label{sec:exp-robustness}

Zero-shot transfer across the five stress suites tests whether closed-loop gains hold beyond the training distribution (Table~\ref{tab:robustness}). With a full-stop fallback, both online planners collide in $1.4\%$ of occluded episodes, each after the fallback is triggered. PG-QRSAC keeps occlusion collisions low and achieves the highest occlusion utility, significantly outperforming Discrete SAC and all safe RL baselines. Under out-of-family walkers and observation noise, it cuts Discrete SAC collisions by at least half, keeps timeouts well below CVaR-CPO and Lag-U, and significantly raises noisy-regime utility over Discrete SAC.

Two extended suites further test pedestrian-count scaling and prior--population mismatch. On dense four-to-five-pedestrian crowd waves, the linear game belief and speed cap process all walkers while the frozen actor selects the three most urgent slots, running at \crowdLatencyMs~ms per decision compared with \aggrLatencyMs~ms under concurrent multi-instance simulator evaluation on the same GPU for nominal walker counts, consistent with the linear scaling of Section~\ref{sec:rollouts}. With more walkers in Eq.~\eqref{eq:psafe}, fewer fine-grid commands remain admissible and Planner (11-cmd) times out more often. PG-QRSAC achieves the highest crowd utility and lowers failures relative to Planner (11-cmd), Discrete SAC, and all safe RL baselines while significantly outperforming all safe RL baselines in utility. Under aggressive-population shift, PG-QRSAC keeps total failures below one percent and significantly outperforms all safe RL baselines in utility.

The near-lane emergence probe in Fig.~\ref{fig:traces}(b) clarifies how proactive pacing, belief-conditioned capping, and below-cap yielding cooperate. Even while the cap stays open, PG-QRSAC approaches more moderately than the online planners. Because of this slower approach, a full stop stays admissible when the posterior $L_0$ belief drives $v_{\mathrm{cap}}$ near zero at $0.8$~s, whereas the safe sets of both planners are already empty. The cap, with one step of full-stop fallback, then halts the vehicle before the conflict zone, and after $v_{\mathrm{cap}}$ reopens the actor creeps forward until walker~1 clears. Without the stop fallback used in Tables~\ref{tab:main_results} and~\ref{tab:robustness}, both online planners strike walker~1, illustrating why the fallback in Eq.~\eqref{eq:cap} is critical.

\begin{figure}[!t]
  \centering
  \includegraphics[width=0.43\textwidth]{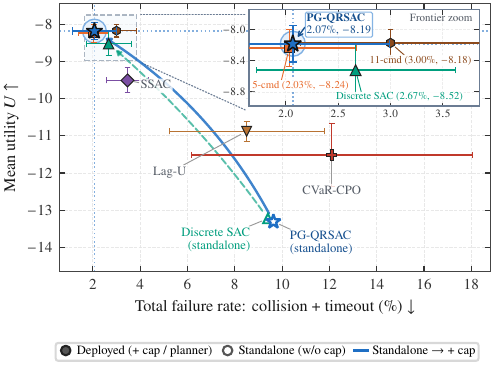}
  \caption{Pooled six-suite safety--efficiency trade-off plotting total failure rate against mean utility $U$ (across-seed $\pm 1$ standard deviation bars). Hollow markers and arrows trace standalone to capped deployment, with the inset magnifying the top-left frontier.}
  \label{fig:generalization}
\end{figure}

Pooled across all six suites in Table~\ref{tab:robustness} and Fig.~\ref{fig:generalization}, PG-QRSAC attains the lowest failure rate (\PoolSixFailTwelveFil\%) and highest utility among the compared learned controllers, significantly outperforming Discrete SAC in both pooled failure rate and utility and all three safe RL baselines in pooled utility. Both online planners query the same game that supplies the cap and prior as model-based references, whereas the shared-cap comparison isolates what closed-loop learning contributes. Relative to these planners, PG-QRSAC matches pooled collisions and utility, with timeouts on par with Planner (5-cmd) and fewer than Planner (11-cmd). It also attains the highest mean utility among all compared controllers under occlusion and dense crowding while querying only the coarse game at runtime. In Fig.~\ref{fig:generalization}, constrained safe RL baselines trade liveness for fewer collisions, with low cap overrides yet far more timeouts, while Discrete SAC relies more on runtime overrides and incurs higher collisions under occlusion, out-of-family walkers, and observation noise. Moving from standalone rollouts to capped deployment shifts both learned policies toward the top-left frontier, placing PG-QRSAC at the leading position among the compared learned controllers. Whereas standalone policies perform comparably without runtime filtering, once the shared cap bounds above-cap risk, closed-loop differences align with below-cap ranking (Proposition~\ref{prop:envelope}(ii)), where PG-QRSAC couples more effectively with belief-conditioned capping through proactive learned speed selection.

\section{Conclusion}
\label{sec:conclusion}

This paper investigated autonomous speed control at unsignalized pedestrian crossings, where an interior hazard band separates yielding from passing first and shielded off-policy learning must trade lower-tail coverage against runtime action restriction. PG-QRSAC addresses this tension by giving one speed cap different roles in training and deployment, supported by fixed-policy contraction, a single-backup lower-tail optimism bound, and a two-term model-risk decomposition. Lifting the cap after capped exploration returns blocked outcomes to replay, and the resulting critics lower their scores ahead of contact, whereas permanently filtered critics stay near zero. Restoring the one-sided cap at deployment sharply cuts fixed-actor failures under game-rollout beliefs while avoiding the upward redirects of per-action masking. A single belief-conditioned coarse game supplies both this cap and the fine-grid prior, with each decision taking about $24$~ms on nominal scenes. Prior-anchored distributional learning ranks the speeds that the cap leaves open, clearing all unobstructed crossings in the main evaluation and maintaining low failure rates across occlusion, out-of-family, noisy, four-to-five-pedestrian crowd, and aggressive-population stress suites. Over \PoolSixN{} CARLA episodes across six suites, the complete controller attains the lowest pooled failure rate (\PoolSixFailTwelveFil\%) and highest utility among the compared learned controllers, significantly outperforming Discrete SAC in both metrics while matching game planners in collisions and utility with fewer timeouts than the fine planner.

Future work will extend the single-step model-risk bounds toward multi-step forward invariance and coupled pedestrians, broaden training across diverse road layouts and naturalistic pedestrian datasets, and apply the same decomposition to highway merging and unprotected turns.

\section*{Code and Data Availability}
All simulation scenes and trajectory logs are generated in CARLA.
Code, checkpoints, and per-episode logs will be released upon publication.

\bibliographystyle{IEEEtran}
\bibliography{IEEEabrv,references}

\end{document}